\documentclass[10pt,twocolumn,letterpaper]{article}

\usepackage[pagenumbers]{cvpr} % To force page numbers, e.g. for an arXiv version

\usepackage{cuted} %< for strip environment

\usepackage{currfile} %< for \currfilebase macro

\usepackage{caption} %< for "\captionof" commands (teaser)
\usepackage{xcolor}
\usepackage{booktabs}
\usepackage{graphicx}
\usepackage{multirow,colortbl}
\usepackage{stfloats}
\usepackage{silence}
\newcommand{\tierA}{15}  % below  -> small change
\newcommand{\tierB}{50}  % at/above -> large change
\definecolor{imp1}{RGB}{120,175,120}  % small gain    (pale green)
\definecolor{imp2}{RGB}{40,175,40}    % medium gain   (bright green)
\definecolor{imp3}{RGB}{0,85,0}       % large gain    (dark green)
\definecolor{reg1}{RGB}{225,130,130}  % small loss    (pale red)
\definecolor{reg2}{RGB}{215,30,30}    % medium loss   (bright red)
\definecolor{reg3}{RGB}{130,0,0}      % large loss    (dark red)

\makeatletter
\newcommand{\dlt}[1]{{\scriptsize%
  \ifnum\fpeval{#1>=\tierB}=1 \color{imp3}%
  \else\ifnum\fpeval{#1>=\tierA}=1 \color{imp2}%
  \else\ifnum\fpeval{#1>=0}=1 \color{imp1}%
  \else\ifnum\fpeval{#1>-\tierA}=1 \color{reg1}%
  \else\ifnum\fpeval{#1>-\tierB}=1 \color{reg2}%
  \else \color{reg3}\fi\fi\fi\fi\fi
  (\ifnum\fpeval{#1>=0}=1 +\else $-$\fi
   \ifnum\fpeval{abs(#1)<1}=1 \fpeval{round(abs(#1),1)}\else\fpeval{round(abs(#1),0)}\fi\%)}}
\newcommand{\res}[2]{#2\,\dlt{\fpeval{(#1-(#2))/(#1)*100}}}
\makeatother

\newcommand{\pt}{{\footnotesize\textcolor{black!55}{Pretrained}}}
\newcommand{\ptv}{{\footnotesize\textcolor{black!55}{VideoMatte240K}}}
\newcommand{\ft}{{\footnotesize +\,\dsname{}}}

\newcommand{\pairsep}{%                soft rule between model pairs
  \arrayrulecolor{black!18}\specialrule{.3pt}{0pt}{0pt}\arrayrulecolor{black}}

\newcolumntype{V}{@{\hspace{3.5pt}}!{\color{black!30}\vrule width .4pt}@{\hspace{3.5pt}}} % dataset divider

\newcommand{\dsname}{\textsc{TeleMatte}}   % dataset name TBD
\newcommand{\dssize}{\textsc{950}}       % final dataset size

\definecolor{cvprblue}{rgb}{0.21,0.49,0.74}
\usepackage[pagebackref,breaklinks,colorlinks,allcolors=cvprblue]{hyperref}

\def\confName{CVPR}
\def\confYear{2027}

\title{TeleMatte: Synthesizing Video Matting Data\\ for Background Replacement in Video Calls}

\author{
\textbf{Prakrut Patel$^{1}$†}, 
\textbf{Ryan Krasinski$^{1}$}, 
\textbf{Haoze Li$^{1}$}, 
\textbf{Katie Sugg$^{1}$*}, 
\textbf{Shikha Vyas$^{1}$*}, 
\textbf{Shreya Ravi$^{1}$*}, \\
\textbf{Mengnan Wang$^{2}$}, 
\textbf{Miao Song$^{2}$}, 
\textbf{Roni Sengupta$^{1}$†} \\
\\[-3mm]
$^{1}$University of North Carolina at Chapel Hill \quad
$^{2}$Lenovo Group Limited \\
\tt\small \{prakrut, ksugg, ronisen\}@cs.unc.edu \\
\tt\small \{rkras, haozli, shikhav, shreyrav\}@unc.edu \quad
\tt\small \{mwang33, msong2\}@lenovo.com \\
\\[-6mm]
\tt\small *Equal contribution. \quad †Corresponding Authors.
}

\begin{document}
\maketitle
\vspace{-0.5em}
\begin{strip}
\centering
\includegraphics[width=\linewidth]{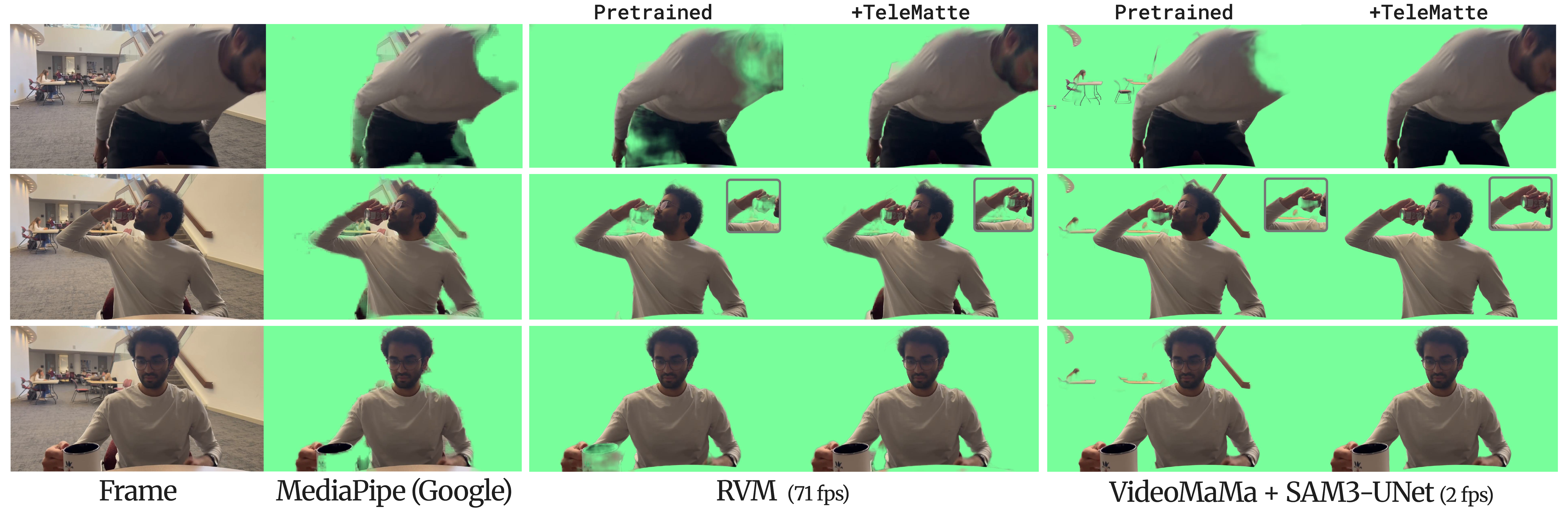}
\captionsetup{hypcap=false}
\captionof{figure}{Existing video matting techniques often produce artifacts in background replacements in a video call. MediaPipe, which powers background
effects in Google Meet, and pretrained RVM cut off held objects and
parts of the body, while pretrained VideoMaMa with SAM3-UNet includes additional
background objects. Finetuning on the proposed \dsname{} fixes these errors.}
\captionsetup{hypcap=true}
\label{fig:\currfilebase}
\end{strip}
\begin{abstract}
Every major teleconferencing platform offers real-time background replacement, yet these systems still fail in common situations -- they cut off objects that the speaker is holding, miss fingers during gestures, and treat people in the background as part of the call. These systems employ real-time, auxiliary-free video matting techniques that learn which objects belong to the foreground from their training data. However, existing datasets rarely contain a variety of scenarios that we often encounter in practice -- object interactions, pose variations, challenging lighting, and complex backgrounds. We argue that the drawbacks of existing video matting are a data problem rather than a modeling one, and present TeleMatte, a video matting dataset and generation pipeline for teleconferencing. TeleMatte generates videos from an attribute grid covering scene, lighting, subject appearance, framing, pose, as well as held and worn objects, labels them with SAM~3 and the guided matting model VideoMaMa, and checks each video and its matte with a hybrid human-VLM quality judge. Across six auxiliary-free models, RVM with ResNet and MobileNet, BiRefNet, VideoMaMa guided with automatic segmentation from GFM, SAM2-UNet and SAM3-UNet, when finetuned on TeleMatte reduces MAD by $60\%$ and MSE by $70\%$ on real-world captures with chroma-keyed ground truth.
\end{abstract}    
\vspace{-1.5em}
\section{Introduction}
\label{sec:intro}

Background replacement is a standard feature of video calls; it can hide a messy room, protect privacy, and keep the attention on the speaker. At its core is video matting, which estimates an alpha matte for every frame, indicating how much each pixel belongs to the foreground. Background replacement requires video matting to run in real-time with a minimal memory footprint on a variety of consumer hardware. Above all, it must run without any auxiliary input; no one in a call should draw a trimap or a mask, or click on themselves to mark the foreground, so the model must decide what is foreground from the RGB frames alone. Despite years of research, background replacement still fails in many everyday situations (Fig.~\ref{fig:teaser}); parts of the body are cut off when off-center, a mug disappears when picked up, and people walking behind the speaker appear as foreground.

These failures have persisted even as architectures have advanced, from recurrent convolutional networks such as RVM~\cite{rvm} to video diffusion models such as VideoMaMa~\cite{videomama} (see Fig.~\ref{fig:teaser}). We argue that the main bottleneck is the data, and that data matters even more for auxiliary-free matting than for guided matting. A guided method receives foreground information through a trimap or mask, and mainly needs to focus on resolving details at the boundary. An auxiliary-free method must learn these foreground memberships through its training data. In teleconferencing, foreground membership is not defined simply as ``a person’’, but also depends on the context. An object can become foreground if the speaker is interacting with it, e.g., drinking from a mug, and humans can become background if they are not the speaker, e.g. crowd in the coffee shop. A model can only learn these rules from data that contains them.

Existing matting datasets were not built for teleconferencing -- portrait~\cite{modnet,p3m}, human-motion~\cite{bgmv2}, and general-object~\cite{dim,gfm,dis} datasets rarely show people interacting
with objects or busy scenes (Section~\ref{subsec:rel-data}), so models
trained on them often fail during calls, as shown in Fig.~\ref{fig:teaser}.

Building a teleconferencing dataset is challenging. Green-screen captures give accurate mattes, but covering enough people, scenes, objects, and lighting takes long capture sessions; footage filmed in real rooms has no matte and needs manual labeling. Either way, a dataset of real people requires many participants, anonymizing the footage, and getting consent to release it. We take a different approach and ask whether video matting data can come from an automated pipeline that can scale using video generative models with a hybrid human-VLM data quality reviewer.

Our pipeline, \dsname{}, generates teleconference-style videos from
prompts that a VLM writes from an attribute grid targeting these
scenarios. It labels each video with text-promptable
segmentation~\cite{sam3} and a per-frame guided matting
model~\cite{videomama}, checks each video and its matte with a quality
judge, and uses the attribute distribution of accepted clips to steer
what is generated next. Human reviewers judge the first $360$ clips to
set a baseline quality, and a VLM judge then scales the dataset to
\dssize{} clips at $1920 \times 1088$ with per-frame alpha mattes.

We finetune three auxiliary-free models, RVM~\cite{rvm} with MobileNet
and ResNet backbones and BiRefNet~\cite{birefnet}, and make
VideoMaMa~\cite{videomama} auxiliary-free by guiding it with three
segmentation models finetuned on \dsname{}. We evaluate on
MS-VCD~\cite{vcd}, real video-call footage with wide demographic and
lighting variation, and \dsname{}-GS, a new green-screen set focused on
human-object interaction. Finetuning on \dsname{} improves all six
models. On \dsname{}-GS, on average, MAD drops by $60\%$ and MSE by $70\%$; on MS-VCD, they drop by $57\%$ and $64\%$ across all six models.

In summary, our contributions are:
\begin{itemize}
  \item \dsname{}, a dataset of \dssize{} teleconference-style 1088p
        videos with per-frame alpha mattes, focused on human-object
        interaction and complex scenes, together with \dsname{}-GS, a real
        green-screen benchmark with chroma-keyed ground truth.
  \item A closed-loop framework that produces video matting data at
        scale by combining video generation, promptable segmentation,
        guided matting, and quality judging, which can run
        automatically with a VLM judge, initialized with minimal human review.
  \item Experiments showing that finetuning on \dsname{} improves all
        six models we test, from a real-time model with under $4$M
        parameters to a diffusion-based pipeline, on real footage with
        low or uneven lighting, cluttered backgrounds, and hand-object
        interaction. On \dsname{}-GS, MAD drops by $60\%$ and MSE by
        $70\%$ on average, and the small, real-time RVM (MobileNet)
        achieves the lowest MAD and MSE of all six models.
\end{itemize}

\section{Related Works}
\label{sec:related}

\begin{figure*}[!b]
  \centering
  \includegraphics[width=0.85\linewidth]{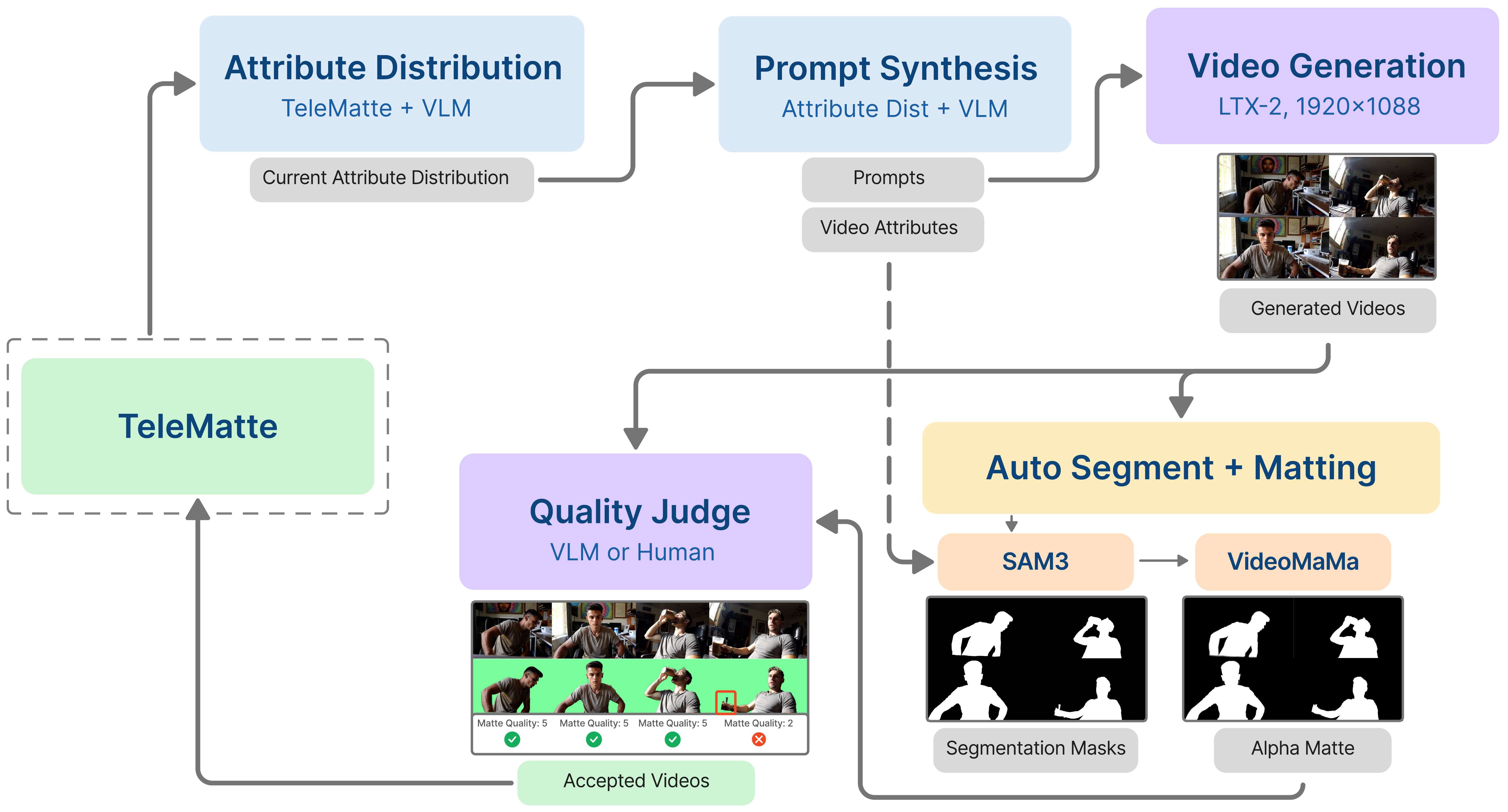}
    \caption{\textbf{\dsname{} construction pipeline.} A VLM writes prompts
    from the current attribute distribution, and LTX-2 generates videos from
    them. SAM~3 segments the subject and objects named in each video's
    attributes, and VideoMaMa turns the masks into alpha mattes. A quality
    judge (VLM or human) accepts or rejects each video and its matte, and
    accepted videos are added to \dsname{}, whose updated attribute
    distribution steers the next round.}
  \label{fig:pipeline}
\end{figure*}
\subsection{Auxiliary-free Matting for Teleconferencing}
\label{subsec:rel-af}

Background replacement in video conferencing uses auxiliary-free video matting techniques that predict an alpha matte for every frame, without any additional input -- trimap, mask, box or text prompts. Without any additional input, it is ambiguous to determine foreground-background membership of objects; hence, most methods design class-specific matting, e.g. focusing on humans or portrait images. 
MODNet~\cite{modnet} decomposes trimap-free portrait matting into
parallel objectives and suppresses flicker with a non-learned
post processing, while RVM~\cite{rvm} designs explicitly for video,
using a recurrent ConvGRU architecture to carry temporal state across
frames at high resolution. SparseMat~\cite{sparsemat} targets ultrahigh
resolution by exploiting spatial and temporal sparsity, propagating
computation only where the matte changes. Related high-resolution
dichotomous segmentation models such as BiRefNet~\cite{birefnet}, despite
not being a formal matting method, produce foreground maps of sufficient
fidelity to serve the same deployment role and are frequently used that
way in practice~\cite{rmbg2, rembg}.

These methods rely heavily on their training data to learn priors on foreground memberships and often struggle with scenes with heavy background clutter, human-object interactions, and multiple humans. We show that the performance of these methods can be significantly improved with better training data produced by \dsname{}.

\subsection{Matting datasets for Teleconferencing}
\label{subsec:rel-data}

Existing matting datasets used for teleconferencing fall into three groups. \emph{Portrait datasets} such as PPM-100~\cite{modnet} and P3M-10k~\cite{p3m} provide high-quality mattes of people, but they mostly contain single-person images with few instances of human-object interaction. \emph{Human video datasets} such as VideoMatte240K~\cite{bgmv2} use $484$ green-screen clips with over $240$K frames to captures a wide range of motion, but they rarely show people interacting with objects. RVM~\cite{rvm}, trained mainly on VideoMatte240K, illustrates this gap -- it handles moving people well but cuts off held objects and raised hands in our benchmark
(Section~\ref{subsec:res-af}). \emph{General object and animal datasets} such as Composition-1k~\cite{dim}, Distinctions-646~\cite{hattmatting}, AM-2k~\cite{gfm}, and
DIS5K~\cite{dis} cover many kinds of foreground, but transfer poorly to
people in a video call. BiRefNet~\cite{birefnet}, trained on DIS5K and other general
segmentation datasets, segments many kinds of objects well but struggles with held objects and fine detail in calls (Section~\ref{subsec:res-af}).

Creating a new matting dataset is hard. Alpha mattes come either from
filming against a green screen or from labeling each frame by hand. Labeling video alpha mattes by hand is resource intensive and close to impossible at scale~\cite{matanyone2}.
As a result, high-quality matting datasets tend to be small and cover few scenes, often proprietary: VM800~\cite{matanyone}, the largest collection of video foregrounds before pseudo-labeled datasets, contains only 826 sequences, and commercial models such as RMBG-2.0~\cite{rmbg2} are trained on proprietary, manually labeled data. Recent work avoids manual labeling by pseudo-labeling real video. VideoMaMa~\cite{videomama} builds MA-V by
converting the SA-V~\cite{sam2} segmentation masks of over $50$K videos
into alpha mattes, and MatAnyone~2~\cite{matanyone2} builds VMReal of about
$28$K clips, by combining two matting models and filtering their output
with a learned quality evaluator. Automatic pseudo-labeling of real videos enables these datasets to scale, but their contents are limited to existing sourced footage, which is general video rather than
teleconferencing. \dsname{} makes it possible to produce such data at scale by controlling the attribute distribution of the generated videos.

\subsection{Auxiliary-Guided Video Matting}
\label{subsec:rel-ag}

Most recent progress in video matting has come from methods that take an extra input alongside the RGB frames, instructing the model which objects to matte. Trimap-guided methods propagate a user-supplied trimap through the
sequence~\cite{dvm,tcvom,otvm,ftpvm}. Mask-guided methods instead use a segmentation mask, usually obtained from a promptable segmentation
model~\cite{sam2,sam3}, and mainly differ in how often they need one. MatAnyone family~\cite{matanyone, matanyone2, matanyonee} needs a mask only for the first frame, while MaGGIe~\cite{maggie} and the VideoMaMa family~\cite{videomama,videomamapp} need a mask for every frame, with VideoMaMa using a video diffusion model~\cite{svd} to turn each mask into a matte. Since a live call cannot supply this guidance, we evaluate VideoMaMa only with masks from automatic segmentation models (Section~\ref{sec:experiments}).
\vspace{-0.15em}
\section{Method}
\label{sec:method}

\dsname{} contains teleconference-style videos with per-frame alpha
mattes, focused on the scenarios where existing background replacement
fails (Figure~\ref{fig:teaser}). Its main focus is human-object
interaction, such as putting on headphones or a hat, picking up and
holding a pen or a mug, and gesturing in detail while speaking, with any
object the subject interacts with labeled as part of the foreground. It
also covers cluttered backgrounds, challenging lighting, workplace and
public spaces, and other people visible in the background.
Figure~\ref{fig:pipeline} shows the closed-loop pipeline that builds it,
whose five stages we describe below.

\subsection{Prompt Synthesis}
\label{subsec:prompts}

We first define an attribute grid over the properties that make alpha matting and background replacement challenging in real-world scenarios. Our goal is to control these attributes and ensure that the generated videos cover a wide range of conditions. Complete details of the attribute grid are provided in the supplementary. The attribute grid consists of: 
(a)~\emph{scene}, the background environment;
(b)~\emph{illumination}, its direction and intensity;
(c)~\emph{subject appearance}, including skin tone, age, gender, and
clothing;
(d)~\emph{camera distance and framing};
(e)~\emph{gesture and pose};
(f)~\emph{interacted objects}, items that are held or handled, such as
pens, cups, paper, phones, and small props; and
(g)~\emph{worn objects}, such as eyewear, headwear, headphones, and
jewelry.

To produce prompts, we sample attribute tuples from the grid. Templating these tuples into a fixed sentence produced prompts that sometimes describe scenes as internally inconsistent or that render poorly. We instead pass each tuple to a VLM (Qwen3-VL-8B~\cite{qwen3}), which expands it into a scene description while preserving 
every sampled attribute.

\subsection{Video Generation}
\label{subsec:generation}

We use LTX-2~\cite{ltx2} to generate all \dssize{} clips at $1920 \times 1088$ resolution. Each clip is five seconds long, decoded to $120$ frames at 24{fps}. The resolution is chosen to match deployment settings, teleconferencing pipelines operate at or near $1080$p.

Generative video models can sometimes produce artifacts or unintended effects.
Because our prompts describe a video call, the most common failure we observe is that the generator draws the video conferencing UI around the call instead of the call itself. Examples are shown in the supplementary. The artifacts we observe are:
(a)~interface elements drawn into the frame, such as window borders,
control bars, participant grids, and name labels;
(b)~burned-in subtitles or captions;
(c)~picture-in-picture insets or split-screen layouts;
(d)~a resolution other than $1920 \times 1088$; and
(e)~occluders between the camera and the subject that would not appear in a real call, and that make it unclear what should count as foreground or background.

A clip with any of these artifacts does not look like a raw video stream, so
it is unusable regardless of how accurate its matte is. Quality Judge (Section~\ref{subsec:judge})
therefore checks each clip for these artifacts and rejects any that
contain one.

\subsection{Auto Segmentation and Matting}
\label{subsec:matting}

We label each clip in two steps -- promptable segmentation finds the foreground in each frame, and a mask-guided video matting model turns these masks into alpha mattes, a strategy also used to build the training data of VideoMaMa~\cite{videomama} and MatAnyone~2~\cite{matanyone2} (Section~\ref{subsec:rel-data}). Unlike these works, which label existing footage, we generate our clips, so the attribute tuple saved during Prompt Synthesis (Section~\ref{subsec:prompts}) records which subjects and objects belong to the foreground. This lets us define the foreground by context rather than by object class.

For segmentation, we use the text prompting capability of SAM~3~\cite{sam3}. Segmenting \texttt{person} alone would cut off held objects at the point of contact, so we give SAM~3 additional text prompts for each held or worn object in the clip's attribute tuple. For example, a clip made using the tuple (gender: man, interacted object: pen, prop: headphones) uses the prompts \texttt{man}, \texttt{pen} and \texttt{headphones}, fixed for the whole clip. Each prompt produces a separate binary mask per frame. We merge these into one composite mask per frame by taking their union, then apply morphological closing to fill the thin gaps where two separately segmented regions meet, such as where a hand holds a pen.

Binary masks cannot represent soft boundaries such as hair, motion blur, and semi-transparent edges. We therefore pass each clip and its per-frame composite masks to VideoMaMa, which refines them into continuous alpha mattes. The resulting video-alpha pair then goes to the Quality Judge (Section~\ref{subsec:judge}).

Defining the foreground by context also gives the model negative
examples, not just the positive ones -- objects that look like foreground objects but should stay in the background. Since scenes and interaction
objects are sampled independently, a subject in a library full of books
may drink from a cup, while a subject in a coffee shop full of cups may
read a book. The same kinds of objects therefore appear as foreground
when held and as background when not, so a model trained on \dsname{}
must learn that foreground depends on interaction rather than on object
class.

\subsection{Quality Judge}
\label{subsec:judge}
\begin{figure*}[!t]
  \centering
  \includegraphics[width=\linewidth]{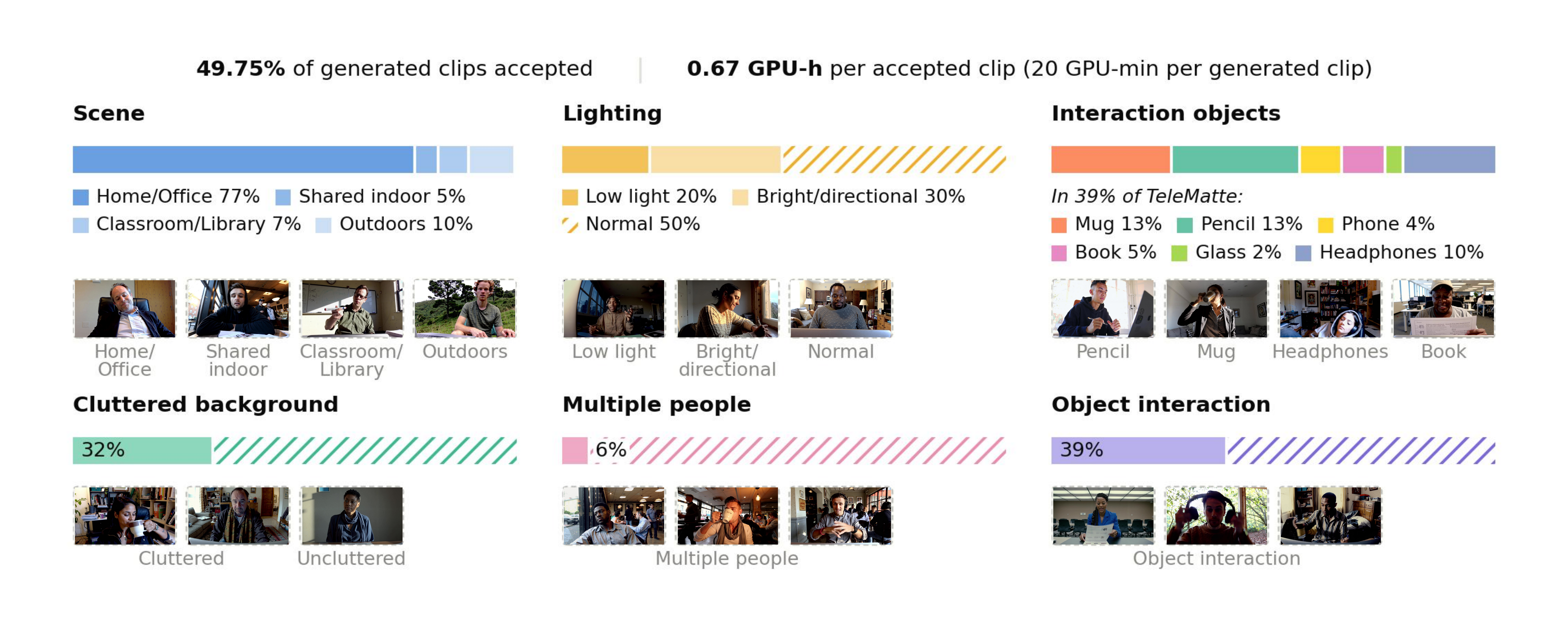}
  \vspace{-10pt}
  \caption{\textbf{Attribute distribution of \dsname{}.} Each bar shows the
  share of accepted clips with each attribute value, labeled by the VLM
  from the videos themselves, with generated examples below. Shares for
  interaction objects are of all clips; $39\%$ of clips include an object
  interaction.}
  \vspace{-4pt}
  \label{fig:attr-dist}
\end{figure*}

Before a clip enters the dataset, we check two kinds of quality. The first is the quality of the generated video -- it must look like a real video call, without artifacts listed in Section~\ref{subsec:generation}. The second is the quality of its matting -- the alpha matte must include the right subjects and objects and must follow their boundaries accurately. A clip is accepted only if it passes both checks.

These checks can be done by a human reviewer or by a VLM judge, and we employ a hybrid approach. We start the loop with human review, which gives an initial set of about $360$ clips with reliable labels (\emph{Base}). Human review, however, takes $3$--$5$ minutes per clip on average, so reviewing $1{,}000$ clips would take about $50$ to $83$ hours, and the cost grows with every new batch of data. We therefore switch to the VLM judge  to scale beyond the initial set.

\noindent\textbf{Human review.}
A human reviewer first watches the generated clip and rejects it if it contains any of the artifacts listed in Section~\ref{subsec:generation}. If the clip passes, the reviewer checks every frame, comparing each original frame with its extracted foreground composited onto a green background, and makes one decision for the whole clip. Like the VLM judge, the reviewer tolerates some errors, but the decision is made on a case by case basis -- a clip is rejected if errors appear in a substantial share of its frames (more than $10\%$), or if they occur during a key interaction.

\noindent\textbf{VLM judge.}
The VLM judge follows the same two steps. We adopt the Prometheus-Vision framework~\cite{prometheusvision}, in which the judge is given a score rubric, writes feedback by describing what it sees, and then gives an integer score from $1$ to $5$; writing the feedback first makes each decision easier to inspect. We use Qwen3-VL-8B~\cite{qwen3} as the judge model. The judge sees $40$ of the $120$ frames in each clip, sampled uniformly (every third frame), and scores each frame separately. In the first pass, it sees only the generated frames and checks for artifacts; clips that fail are rejected before their mattes are checked. In the second pass, it receives the same set of sampled frames alongside the extracted foreground composited onto a green background, so it can compare what should be in the foreground with what was actually kept. The rubric covers two kinds of failure. Matting failures include halos around the subject, patchy alpha, parts of the subject cut off, and other errors in the matte. Membership failures include a foreground object missing from the matte, which happens when SAM~3 fails to find it, and background people or objects wrongly included. The second case is common in busy scenes such as in a coffee shop using the prompts \texttt{man} and \texttt{coffee cup} matches to every man and every cup in view, not only the subject and the cup they are holding.

\noindent\textbf{Acceptance rule.}
For the VLM judge, a frame fails if it scores $2$ or lower, and a clip is accepted if no more than $30\%$ of its sampled frames fail, that is, at most $12$ of $40$. We do not reject a clip for a single failing frame because we observed that fast motion and low light can cause a few
frames to fail while the rest of the clip is labeled well. Unlike the human reviewer, the VLM judge sees only $40$ frames and treats them all equally, regardless of when errors occur. Clips accepted by either judge are added to the dataset and counted in the attribute distribution (Section~\ref{subsec:dist}).

\begin{table*}[!t]
  \centering
  \small                                  % back to the original font size
  \setlength{\aboverulesep}{0pt}
  \setlength{\belowrulesep}{0pt}
  \setlength{\tabcolsep}{2.1pt}
  \renewcommand{\arraystretch}{1.08}
  \begin{tabular}{@{}l l cccc V cccc@{}}
    \toprule
    & & \multicolumn{4}{cV}{MS-VCD \emph{(pseudo-GT)}}
      & \multicolumn{4}{c}{\dsname{}-GS \emph{(chroma-key GT)}} \\
    \cmidrule(lr){3-6}\cmidrule(lr){7-10}
    Method & Training
      & MAD$\downarrow$ & MSE$\downarrow$ & Grad$\downarrow$ & dtSSD$\downarrow$
      & MAD$\downarrow$ & MSE$\downarrow$ & Grad$\downarrow$ & dtSSD$\downarrow$ \\
    \midrule
    \multicolumn{10}{l}{\emph{Guided: VideoMaMa + segmentation model}} \\
    GFM & \ptv
      & 135.26 & 124.06 & 40.57 & 2.92 & 134.45 & 119.75 & 34.54 & 4.18 \\
      & \ft
      & \res{135.26}{7.11} & \res{124.06}{4.55} & \res{40.57}{3.85} & \res{2.92}{1.53}
      & \res{134.45}{15.77} & \res{119.75}{10.86} & \res{34.54}{7.61} & \res{4.18}{3.55} \\
    \pairsep
    SAM2-UNet & \ptv
      & 20.56 & 17.72 & 12.11 & 1.45 & 48.84 & 41.92 & 30.15 & 3.38 \\
      & \ft
      & \res{20.56}{1.09} & \res{17.72}{0.36} & \res{12.11}{0.94} & \res{1.45}{0.82}
      & \res{48.84}{12.22} & \res{41.92}{7.95} & \res{30.15}{6.66} & \res{3.38}{3.06} \\
    \pairsep
    SAM3-UNet & \ptv
      & 51.08 & 44.55 & 26.67 & 1.93 & 77.22 & 68.98 & 44.69 & 3.38 \\
      & \ft
      & \res{51.08}{1.11} & \res{44.55}{0.33} & \res{26.67}{0.88} & \res{1.93}{0.63}
      & \res{77.22}{13.73} & \res{68.98}{9.45} & \res{44.69}{6.66} & \res{3.38}{3.09} \\
    \pairsep
    SAM~3 & {\footnotesize\textcolor{black!55}{Prompt: \texttt{person}}}
      & 9.08 & 7.05 & 6.52 & 1.78 & 23.66 & 18.48 & 9.11 & 4.51 \\
    \midrule
    \multicolumn{10}{l}{\emph{Auxiliary-free}} \\
    RVM (MobileNet) & \pt
      & 8.27 & 4.15 & 9.06 & 3.19 & 15.98 & 9.76 & 18.82 & 4.94 \\
      & \ft
      & \res{8.27}{7.40} & \res{4.15}{3.41} & \res{9.06}{11.67} & \res{3.19}{3.18}
      & \res{15.98}{8.30} & \res{9.76}{3.02} & \res{18.82}{13.32} & \res{4.94}{3.32} \\
    \pairsep
    RVM (ResNet) & \pt
      & 7.68 & 3.53 & 8.67 & 2.96 & 24.31 & 16.79 & 17.62 & 5.14 \\
      & \ft
      & \res{7.68}{7.04} & \res{3.53}{3.24} & \res{8.67}{10.42} & \res{2.96}{3.01}
      & \res{24.31}{9.22} & \res{16.79}{4.00} & \res{17.62}{12.67} & \res{5.14}{3.29} \\
    \pairsep
    BiRefNet & \pt
      & 4.62 & 2.38 & 2.97 & 2.85 & 15.61 & 10.58 & 11.39 & 5.30 \\
      & \ft
      & \res{4.62}{2.93} & \res{2.38}{0.86} & \res{2.97}{3.80} & \res{2.85}{1.83}
      & \res{15.61}{14.74} & \res{10.58}{8.54} & \res{11.39}{10.61} & \res{5.30}{4.34} \\
    \bottomrule
  \end{tabular}
  \caption{\textbf{Video matting before and after finetuning on \dsname{}.}
  In guided rows, VideoMaMa is frozen and driven by a segmentation model
  trained on VideoMatte240K or finetuned on \dsname{}; SAM~3 with a fixed
  prompt is an off-the-shelf baseline. Parentheses give the relative change
  from the row above (green: better, red: worse). MS-VCD references are
  generated by VideoMaMa, so guided rows on MS-VCD mainly measure mask
  agreement.}
  \vspace{-0.5em}
  \label{tab:main}
\end{table*}

\subsection{Attribute Distribution}
\label{subsec:dist}

Sampling attribute tuples uniformly from the grid (Section~\ref{subsec:prompts}) does not ensure good coverage across attributes, because the attributes we request are not always the attributes we get. The video generator has its own biases, so a clip does not always match its prompt: a prompt asking for a library scenario may produce a scene that looks closer to a home/office setup. Matting and segmentation often fail on certain attributes more than others, as a result, the accepted clips are unevenly spread across the grid.

Hence, rather than generating the data at one shot, which would produce a dataset with unfair attribute coverage, we implement a control loop mechanism to ensure future generated clips capture more under-represented attributes ensuring fair coverage across all attributes in the grid. The control loop generates a batch of clips with alpha mattes that passes VLM or human reviewer and then re-evaluate attributes that are under-represented across all accepted clips and uses that to adjust sampling and prompt synthesis for the next round. To calculate attribute distribution, we use a VLM that labels each clip from what appears in the video rather than from what prompts were used to create it. We reuse Qwen3-VL-8B VLM from Prompt Synthesis, which sees $40$ uniformly sampled frames of the generated video and assigns the clip a value for each attribute that makes matting diverse and challenging, such as the scene, lighting, cluttered background, multiple people visible, and the objects that the subject interacted with. The new attribute distribution is passed back to Prompt Synthesis, which samples each attribute according to it, favoring values that are under-represented. Repeating this over successive batches improves coverage of under-represented attributes.

Figure~\ref{fig:attr-dist} shows the resulting attribute distribution of the accepted clips, with generated examples for each attribute. Half the clips have challenging lighting ($20\%$ low light and $30\%$ bright or directional), about a third have cluttered backgrounds, and $39\%$ include an interaction with an object. Some attributes remain under-represented, such as scenes with multiple people ($6\%$) and settings other than a home or office. This reflects both the
generator's biases and difficulty of these scenes -- with several people or many objects in view, segmentation model often picks up the wrong people or objects, resulting in matting failure and are rejected by the Quality Judge at a higher rate.
\section{Experiments}
\label{sec:experiments}

\begin{table}[!b]
  \centering
  \small
  \setlength{\tabcolsep}{3pt}
  \resizebox{\columnwidth}{!}{%
  \begin{tabular}{l l l r r}
    \toprule
    Model & Backbone & Pretraining data & Params & FPS \\
    \midrule
    \multicolumn{5}{l}{\emph{Auxiliary-free}} \\
    RVM (MobileNet) & MobileNetV3 & VM240K, IM, COCO, YTVIS & 3.7M & 104$^\dagger$ \\
    RVM (ResNet)    & ResNet50    & VM240K, IM, COCO, YTVIS & 26.9M & 71$^\dagger$ \\
    BiRefNet        & Swin-L      & DIS5K, HRSOD, COD10K & 220M & 17$^\ddagger$ \\
    \midrule
    \multicolumn{5}{l}{\emph{Guided matting}} \\
    VideoMaMa       & SVD         & Synthetic composites    & -- & 2.3$^\ast$ \\
    \midrule
    \multicolumn{5}{l}{\emph{Segmentation guides}} \\
    GFM             & ResNet-34   & VM240K (ours)           & 55M & 96$^\ast$ \\
    SAM2-UNet       & Hiera-L     & VM240K (ours)           & 217M & 29$^\ast$ \\
    SAM3-UNet       & SAM~3 ViT   & VM240K (ours)           & 449M & 34$^\ast$ \\
    \bottomrule
  \end{tabular}}
    \caption{\textbf{Benchmarked models.} VM240K: VideoMatte240K; IM:
  ImageMatte; YTVIS: YouTubeVIS; ``ours'' marks our additional VM240K
  pretraining before finetuning. FPS is $^\dagger$author-reported (1080p,
  GTX~1080~Ti), $^\ddagger$repo-reported ($1024^2$, RTX~4090, fp16), or
  $^\ast$measured by us (1080p, RTX~A6000).}
  \label{tab:models}
\end{table}

Background replacements during teleconferencing must run in real time and should not require any additional guidance (trimaps, mask, prompts, etc). Hence we evaluate the impact of our dataset \dsname{} by finetuning three auxiliary-free models, RVM (MobileNet), RVM (ResNet)~\cite{rvm}, and BiRefNet~\cite{birefnet}, and one per-frame guided matting model, VideoMaMa~\cite{videomama}, guided with three auto-segmentation models GFM~\cite{gfm}, SAM2-UNet~\cite{sam2unet} and SAM3-UNet~\cite{sam3unet}.
Since these segmentation models start from VideoMatte240K pretraining, we also guide VideoMaMa with an off-the-shelf segmenter as a baseline -- SAM~3~\cite{sam3} with the fixed text prompt \texttt{person}. A fixed prompt needs no input from the user, so this pipeline is also auxiliary-free, and it shows how a strong foundation segmenter performs without being trained on teleconferencing data.
Table~\ref{tab:models} summarizes each model; training details are in the
supplementary.

The two groups use time differently. RVM carries information between frames through its recurrent decoder, while BiRefNet and all three segmentation models process each frame on its own; in the guided pipelines, temporal consistency comes only from VideoMaMa, which processes the video in short chunks and needs a mask for every frame. From GFM, we use only the Glance Decoder output, treated as a segmentation mask. None of the segmentation models were trained to segment people, so we first train each on VideoMatte240K to give it a starting point comparable to RVM, then finetune on \dsname{}, keeping VideoMaMa as released. The speed of a guided pipeline is set almost entirely by VideoMaMa, so none of them can run during a live call, whereas both RVM models run in real time.

\subsection{Evaluation Protocol}
\label{subsec:eval-protocol}

\begin{figure*}[!t]
  \centering
  \includegraphics[width=0.9\linewidth]{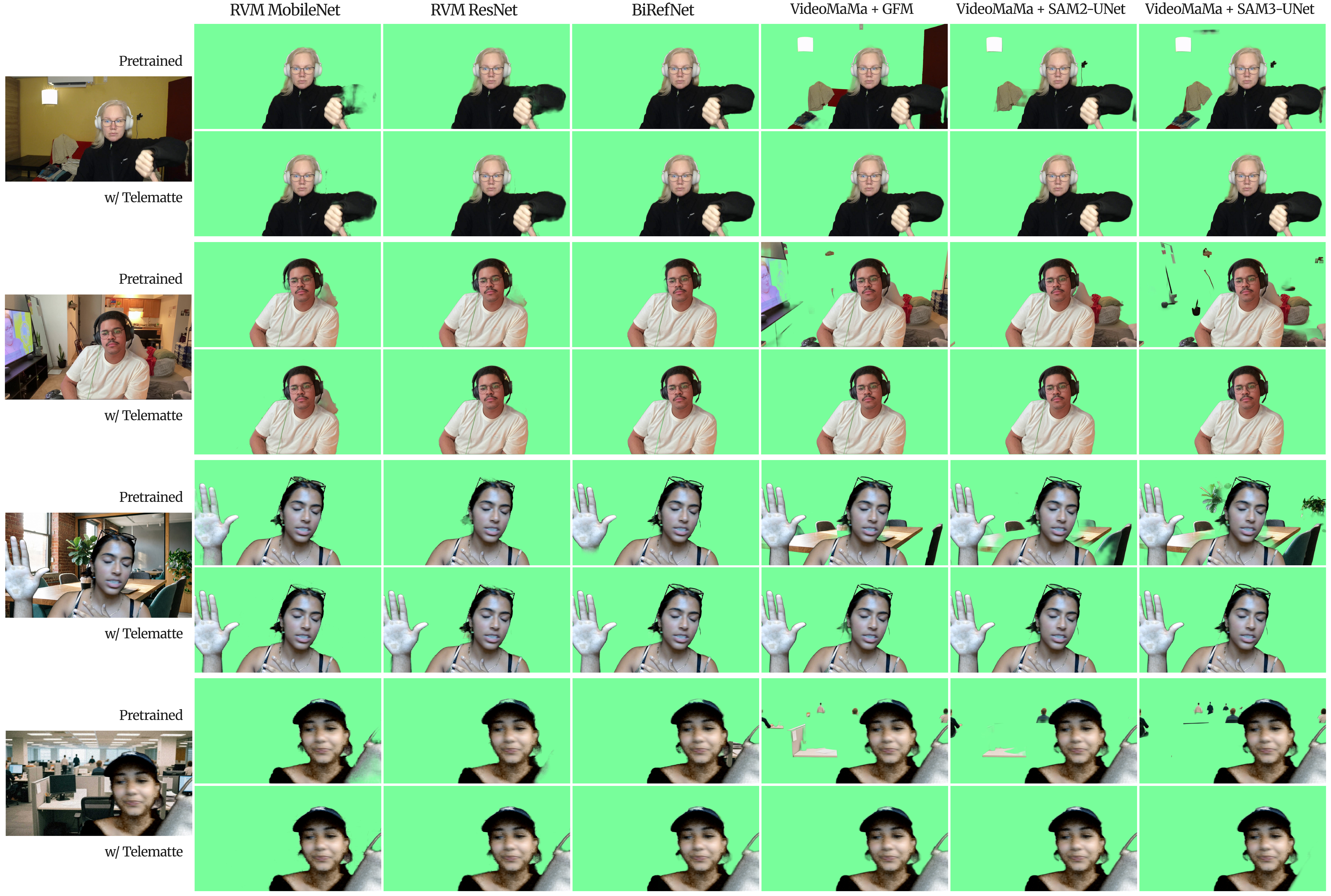}
  \caption{\textbf{Finetuning on \dsname{}.} Top two
    rows: MS-VCD. Bottom two rows: \dsname{}-GS, composited onto new
    backgrounds. Before finetuning, the auxiliary-free methods leave holes
    or drop body parts and held objects, while the guided pipelines keep
    background objects and people. Finetuning fixes these errors in all but
    one case: with SAM3-UNet, the held bottle in the last row is still
    missing.}
  \vspace{-0.5em}
  \label{fig:qualitative}
\end{figure*}

\noindent\textbf{Datasets.}
We evaluate on two real-video sets, neither of which overlaps with
\dsname{}.

\emph{MS-VCD}~\cite{vcd} is a video conferencing collection. It has no
alpha annotations, so we score against reference mattes produced by VideoMaMa~\cite{videomama}. To obtain pseudo ground-truth alpha matte from VideoMaMa we follow the same alpha matte generation method introduced in Sec.~\ref{subsec:matting}, with human labels for foreground membership. We evaluate on videos in the dataset that match our target resolution,
without subsampling. MS-VCD contains no props and no interaction
between subjects and objects, but covers a wide range of age,
gender, skin tone, and lighting, which is what makes it useful as an in-the-wild check.

\emph{\dsname{}-GS} is a green-screen teleconferencing set we capture
and will release: 24 clips averaging roughly 40 seconds, recorded at
1920$\times$1080, covering three subjects with varied props and
interactions. Alpha mattes are extracted from green-screen footage by chroma keying in DaVinci
Resolve. The foreground layer is composited with a background image to form clips in \dsname{}-GS. What \dsname{}-GS adds is a new set of interaction with objects absent from training (an orange ball, a soda can, pair of sunglasses), lighting conditions (direct sun outdoors, uniform indoor lighting, and low diffuse light on a staircase), and motion -- subjects and props entering and leaving frame.

\noindent\textbf{Metrics.}
We report MAD and MSE for accuracy, Grad~\cite{rhemann2009} for boundary fidelity, and dtSSD~\cite{erofeev2015} for temporal consistency. All four are computed over every frame of every clip and averaged, consistent with standard practice in the video matting literature~\cite{rvm,matanyone}. Because published implementations differ in how they normalize and scale these metrics, we recompute all of them with a single evaluation script applied uniformly across methods; script and normalization details are given in the supplementary.

Table~\ref{tab:main} reports all six methods before and after finetuning on \dsname{}. Treating \dsname{}-GS as the main result, since it contains dynamic interactions and its ground truth comes from chroma keying rather than from a model.

\subsection{Auxiliary-free Methods}
\label{subsec:res-af}

MS-VCD contains no object interaction, so finetuning on \dsname{} checks that performance on general footage is not lost. MAD and MSE improve for all three models, by $8$--$37\%$ and $8$--$64\%$. As (Figure~\ref{fig:qualitative}, top) shows, the noisy boundaries that the pretrained models produced near the hands and headphones in dark or one-sided lighting disappears. Grad, however, gets worse by $20$--$29\%$; since the MS-VCD references come from VideoMaMa, this may partly reflect differences in boundary style rather than quality.

On \dsname{}-GS, all three models improve on all metrics. RVM gains the most -- MAD drops by $48\%$ (MobileNet) and $62\%$ (ResNet), and MSE by $69\%$ and $76\%$. RVM MobileNet, which is the smallest and fastest model we test, has the lowest MAD and MSE of all six methods after finetuning on \dsname{}. BiRefNet gains less in MAD ($6\%$) but improves dtSSD by $18\%$. Qualitatively, the pretrained models struggled with hands, details near the head region, and parts of the held objects, all of which are kept after finetuning (Figure~\ref{fig:qualitative}, bottom).

\subsection{Guided Methods}
\label{subsec:res-guided}

On MS-VCD, the reference mattes are produced by VideoMaMa, so the guided rows mainly measure how well the segmentation masks agree with each other, and we do not compare them with the auxiliary-free rows on this set. Qualitatively, the pretrained segmentation models keep background objects as foreground, and with GFM even a person on the television is considered part of the foreground. However, after finetuning we observed correct foreground and background memberships resulting in correct alpha mattes.

On \dsname{}-GS, after finetuning only the segmentation model, with VideoMaMa kept as released, MAD reduces by $75$--$88\%$, and MSE reduces by $81$--$91\%$. The pretrained models consider furniture, plants, and distant coworkers as foreground; which are not present after finetuning, and SAM2-UNet and SAM3-UNet achieve the lowest Grad of all methods ($6.66$), as VideoMaMa refines boundaries well once provided with a correct mask. Gains in dtSSD are smaller ($9$--$15\%$), since temporal consistency comes from VideoMaMa, which we do not finetune. The off-the-shelf SAM~3 baseline with the fixed prompt \texttt{person} outperforms the VideoMatte240K-trained segmentation models, but still falls well behind all three after finetuning on \dsname{} ($23.66$ vs.\
$12.22$--$15.77$ MAD), showing that a strong foundation segmenter alone is not enough for teleconferencing. Some failures still remain, such as with SAM3-UNet, where the held bottle in the last example is still dropped.

\subsection{Performance with Data Scaling}
\label{subsec:ablations}

\begin{figure}[!t]
  \centering
  \includegraphics[width=\columnwidth]{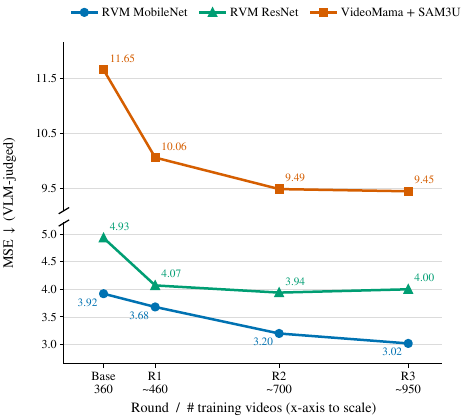}
  \caption{\textbf{Performance with data scaling.} Matting error, MSE ($\downarrow$), reduces after more videos are created using VLM judges beyond the initial 360 videos created by a human judge.}
  \vspace{-0.5em}
  \label{fig:vlm-scaling}
\end{figure}

We start from the human-judged \emph{Base} set consisting of $360$ clips and run three iterations of the loop with the VLM Judge, growing the dataset to about $460$, $700$, and $950$ clips, and finetune on all accepted clips after each round (Figure~\ref{fig:vlm-scaling}). All three models improve as data is added, with MSE dropping by $19$--$23\%$ from Base to R3. RVM (MobileNet) improves with every round without leveling off, while RVM (ResNet) gains most in the first round and VideoMaMa with SAM3-UNet in the first two. The attribute distribution across rounds is discussed in detail in the supplementary.
\section{Conclusion}
\label{sec:conclusion}

We argued that background replacement in video calls is limited mainly by training data rather than model design. Auxiliary-free models must learn which objects belong to the foreground, yet existing datasets rarely show the cases that matter in during a live call, such as held and worn objects or multiple people in the background. We presented \dsname{}, a
closed-loop pipeline that generates teleconference-style videos, labels them with promptable segmentation and guided matting, checks them with a quality judge, and steers new generation toward under-represented attributes. Finetuning on \dsname{} improved all six models. Real-time RVM (MobileNet) model achieved the lowest MAD and MSE on our green-screen benchmark. Performance kept improving as the VLM judge grew the dataset beyond the human-reviewed base set.

\section{Acknowledgement}
\label{sec:acknowledgement}

This research was supported in part by Lenovo Research (Morrisville, NC). We thank the members of the Lenovo Research team for their valuable support and assistance.
{
    \small
    \bibliographystyle{ieeenat_fullname}
    \bibliography{main}
}


\end{document}